\documentclass[10pt]{article}

\usepackage[margin=1in]{geometry}
\usepackage{parskip}
\usepackage[T1]{fontenc}
\usepackage{lmodern}
\usepackage{microtype}

\usepackage{amsmath}
\usepackage{amssymb}
\usepackage{amsthm}
\usepackage{mathtools}
\usepackage[italicdiff]{physics}
\usepackage{bm}
\usepackage{bbm}
\usepackage{nicefrac}
\usepackage{cancel}

\allowdisplaybreaks

\usepackage[dvipsnames]{xcolor}
\usepackage{graphicx}
\usepackage{booktabs}
\usepackage{array}
\usepackage{makecell}
\usepackage{adjustbox}
\usepackage{float}
\usepackage{wrapfig}

\usepackage{tikz}
\usepackage{tikz-cd}
\usetikzlibrary{calc, positioning, arrows.meta}

\usepackage[algo2e,ruled]{algorithm2e}

\usepackage{caption}
\usepackage[shortlabels]{enumitem}
\usepackage{needspace}
\usepackage{multicol}
\usepackage{listings}
\usepackage{verbatim}
\usepackage{xspace}
\usepackage{import}

\newcommand{\citet}{\cite}
\newcommand{\citep}{\cite}

\usepackage[
    colorlinks=true,
    linkcolor=blue,
    citecolor=ForestGreen,
    urlcolor=blue
]{hyperref}

\newfloat{protocol}{tbp}{lop}
\floatname{protocol}{Protocol}

\newtheorem{theorem}{Theorem}[section]
\newtheorem*{theorem*}{Theorem}
\newtheorem{lemma}[theorem]{Lemma}

\theoremstyle{definition}

\theoremstyle{remark}

\newcommand{\ind}[1]{\mathbbm{1}\qty{#1}}

\title{Optimal Robust Pricing
via Online Product Design}

\newcommand{\authormail}[1]{%
    \footnotesize\href{mailto:#1}{#1}%
}

\author{
    Kalana K.~Kalupahana\thanks{Equal contribution.}\\
    \authormail{kalana.kalupahana@cwi.nl}\\
    \small CWI, Amsterdam
    \and
    Francesco Emanuele Stradi\footnotemark[1]\\
    \authormail{francescoemanuele.stradi@polimi.it}\\
    \small Politecnico di Milano
    \and
    Bart P.G.~van Parys\\
    \authormail{bart.van.parys@cwi.nl}\\
    \small CWI, Amsterdam
}

\date{December 31, 2026}

\hypersetup{
    pdftitle={Optimal Robust Pricing via Online Product Design},
    pdfauthor={Kalana K. Kalupahana, Francesco Emanuele Stradi, Bart P. G. van Parys}
}

\begin{document}

\maketitle

\begin{abstract}
\noindent
We study \emph{deterministic robust pricing}, where a seller
repeatedly offers a good to buyers who share a common but
unknown valuation. At each round, the seller posts a price
and observes only whether the buyer purchases the good.
In particular, the seller has to face the following
trade-off: posting a price below the valuation earns less
than the seller could have charged, while posting a price
above it leads to a missed sale.
In \emph{robust} pricing, the seller must also account for
the possibility that an adversary corrupts the purchase
decision in up to $C$ of the $T$ rounds.
We show that, when the seller knows $C$, the optimal regret
for deterministic algorithms is
$\Theta\left(C+\frac{(C+1)\log\log T}{\log(C+2)}\right)$
for every $0\le C\le T$.
Our approach builds on independent online product design,
where the seller chooses both a product and its price.
Specifically, we develop a regret-optimal exploration
procedure for this problem and adapt it to robust pricing
by maintaining $C+1$ virtual upper bounds on the valuation
and using safety checks to detect corruptions.
We also provide a matching lower bound, obtained by adapting the adversarial construction of~\citet{EmamjomehZadeh2021} for product design to any number of products and any horizon, and transferring it to robust pricing.
Together, these results characterize the optimal
dependence on $C$ and $T$ in the intermediate regime
left open by the bounds of~\citet{Gupta2025}
and~\citet{KSCM26}.
\end{abstract}

\newpage

\tableofcontents

\newpage

\section{Introduction}

Dynamic pricing is a fundamental problem in online learning, first studied by \citet{KleinbergLeighton2003}. In its simplest form, a seller with an unlimited supply of a single good interacts with a sequence of buyers over $T$ rounds. All buyers share a common valuation $v\in[0,1)$, which is unknown to the seller. At each round $t$, the seller posts a price $p_t\in[0,1]$ and observes only whether the buyer purchases the good. A purchase occurs whenever $p_t\le v$, in which case the seller earns $p_t$. The seller thus faces two different costs while learning $v$. Posting a price below $v$ guarantees a sale but forgoes $v-p_t$ in revenue, whereas posting a price above $v$ costs the seller the entire sale. Despite this asymmetry, \citet{KleinbergLeighton2003} show that the seller can achieve regret of order $\Theta(\log\log T)$ relative to always posting the optimal price $v$, and that this rate is optimal.

In this paper, we study \emph{robust pricing}, where buyers may deviate from the purchase decision prescribed by their common valuation. Specifically, an adversary may corrupt the purchase decision in at most $C$ rounds. On such a round, a buyer may decline a price below their valuation or accept a price above it. Let $\sigma_t\in\{0,1\}$ denote the purchase decision observed by the seller, so that the revenue at round $t$ is $p_t\sigma_t$. The seller's goal is to minimize the regret relative to the revenue $Tv$ obtainable by a seller who knows $v$ in the absence of corruptions, that is:
\[
    R_T = Tv-\sum_{t=1}^T p_t\sigma_t.
\]
The difficulty is that a corrupted decision can also affect the prices posted in later rounds. For instance, if the good does not sell at a
price below $v$, a seller who trusts that observation may continue to underprice the good long after the corruption occurred.
When the corruption budget $C$ is known, \citet{Gupta2025} obtain an expected regret bound of $\mathcal{O}((C+1)\log\log T)$ in the one-dimensional setting.\footnote{Their result is provided for the multi-dimensional contextual setting. Here, we provide their bound for a dimension $d=1$.} This guarantee recovers the optimal $\Theta(\log\log T)$ rate for constant $C$. They also show that no deterministic algorithm can achieve $\mathcal{O}(C+\log\log T)$ regret in general, leaving open how much of the dependence on $T$ is necessary to obtain a linear dependence on $C$. More recently, \citet{KSCM26} showed that $\mathcal{O}(C+\log T)$ regret is achievable. Notice that their bound is optimal for $C=\Omega(\log T)$, since an adversary can easily force $\Omega(C)$ regret. These results characterize the two extremes, but leave a gap when the corruption budget grows with $T$ and remains sublogarithmic.

Thus, the following question remains open:
\begin{quote}
\centering
\emph{Can we characterize, up to constant factors, the optimal regret of deterministic robust pricing for every horizon $T$ and every known corruption budget $C$?}
\end{quote}
In this paper, we answer this question in the affirmative. Specifically, for every horizon $T$ and known corruption budget $C$, we show that the minimax regret for deterministic robust pricing is $\Theta\left(C+\frac{(C+1)\log\log T}{\log(C+2)}\right)$, closing the gap left by \citet{Gupta2025} and \citet{KSCM26}. To do so, we also resolve the corresponding question for independent online product design studied by \citet{EmamjomehZadeh2021}, showing that the minimax regret for deterministic algorithms with $1\le n\le T+1$ products is $\Theta\left(n+\frac{n\log\log T}{\log(n+1)}\right)$.

\subsection{Original Contribution and Techniques}

As a fundamental step toward our result for deterministic robust pricing, we first consider independent online product design, which will provide the exploration procedure used in our robust pricing algorithm. In this problem, the seller has $n$ products with unknown valuations $v_1,\ldots,v_n$. At each round, the seller chooses a product and posts a price, observing only whether the selected product is purchased. The seller's regret is measured against the revenue obtained by always offering the most valuable product at its valuation. Thus, a sale provides information about the
price that one product can sustain, while
observing that a product is not sold leaves
open the possibility that another product be sold for more.
Our first result characterizes the optimal regret
as a function of the number of products $n$
and the horizon $T$.

\begin{theorem*}\textnormal{[Informal version of Theorems~\ref{lem:product-upper} and~\ref{cor:product-lower}]}
The optimal worst-case regret for deterministic online product design is
$
    R_T=\Theta\left(
        n+\frac{n\log\log T}{\log(n+1)}
    \right).
$
\end{theorem*}
Intuitively, our algorithm maintains a common
price $a$ that would surely lead to a sale for
at least one product, together with an upper
bound $b_i$ on the valuation of each product $i$.
The algorithm explores only products whose
upper bounds satisfy $b_i>a+1/T$.
Exploration proceeds in blocks.
At the beginning of each block, the seller
selects the product with the largest upper
bound and repeatedly offers it at increasing
prices, updating $a$ to the posted price
after each sale.
The main algorithmic choice is how quickly
to raise the price during a block.
To see the trade-off, let $m$ and $M$ be the
smallest and largest gaps $b_i-a$ among the
products still under exploration at the beginning of the block.
Since the best product has valuation at most
$a+M$, each sale at a price above $a$ incurs
regret at most $M$.
The algorithm can therefore afford order $1/M$
sales within a block while incurring only
constant regret.
This motivates increasing the price in steps
of $mM/2$.
If the selected product is not sold,
the block ends and its upper bound drops
to within $mM/2$ of the current price $a$.
Otherwise, the block ends after at most
$\lceil 2/M\rceil$ sales, when a product
with the smallest initial gap is no longer
explored.
The proof of the upper bound therefore reduces to counting exploration blocks.
To see why the number of blocks is small,
consider first the case of a single product.
In this case $m=M$, so whenever the product
does not sell, its gap decreases from $M$
to at most $M^2/2$.
A repeated application of this update brings
the gap below $1/T$---which is then sufficient to attain constant regret---after only
$\mathcal{O}(\log\log T)$ blocks.
With several products, whenever the selected
product does not sell, its gap decreases
from $M$ to at most $mM/2$, which is at most
half the smallest gap at the start of the block.
The product that was hardest to rule out thus
makes substantial progress in a single block.
Our proof counts how often this can happen
across the $n$ products, while each block
ending in a sale removes at least one product
from further exploration.
Finally, for the matching lower bound, we revisit the adversarial construction of \citet{EmamjomehZadeh2021}, obtaining a lower bound that applies across the full range of $n$ and $T$.

We then turn to robust pricing, where all buyers share a single
unknown valuation $v$, but up to $C$ purchase
decisions may be corrupted.
In such a setting, we maintain a common price $a$ and $C+1$
virtual upper bounds on $v$, which we explore
jointly using our product design procedure.
Specifically, whenever the good is not sold during the
exploration, only one of the virtual upper
bounds is updated.
Thus, even if each corrupted observation
brings a different upper bound below $v$,
at least one remains valid.
The same principle underlies the reduction of~\citet{Gupta2025},
who run $C+1$ copies of an algorithm for uncorrupted pricing and use
$C+1$ indices in the cautious buyer model, where corruptions can only
prevent sales.
In our setting, however, corruptions can also induce sales at prices above $v$.
Indeed, a single such sale may raise the common price
$a$ above $v$, affecting all $C+1$ gaps
simultaneously.
To address this additional challenge, we adapt
the safety checks and backtracking procedure
employed by~\citet{KSCM26}.
Before starting a new block, the seller
posts the current price $a$.
If the good is not sold, the algorithm
undoes the most recent exploration block,
if any, by restoring $a$ and all the $C+1$
virtual upper bounds to their values at
the beginning of that block.
We show that each exploration block undone by
the algorithm can be associated with a distinct
corrupted observation. Thus, the algorithm
undoes at most $C$ exploration blocks.
Finally, for the lower bound, the reduction of \citet{Gupta2025} transfers our product-design lower bound to robust pricing by taking $n=C+1$.

Together, these arguments yield our main result.
\begin{theorem*}\textnormal{[Informal version of Theorems~\ref{lem:pricing-upper} and~\ref{cor:pricing-lower}]}
The optimal worst-case regret for deterministic robust pricing is $
    R_T=\Theta\left(
        C+\frac{(C+1)\log\log T}{\log(C+2)}
    \right).$
\end{theorem*}

\subsection{Related Works}

In this section, we summarize the works which are mainly related to ours.

\paragraph{Dynamic pricing}
In their seminal work, \citet{KleinbergLeighton2003} study repeated posted-price sales to buyers who share a fixed unknown valuation. They show that a seller observing only purchase decisions can achieve regret of order $\Theta(\log\log T)$. In contextual pricing, the seller observes a $d$-dimensional feature vector before posting each price, and the buyer's valuation is a linear function of these features. For this setting, \citet{Liu2021} obtain a regret bound of $\mathcal{O}(d\log\log T+d\log d)$, matching the $\Omega(d\log\log T)$ lower bound up to the additive $d\log d$ term.

\paragraph{Robust pricing} A different line of work keeps a fixed valuation model and allows an adversary to corrupt some of the purchase decisions. \citet{Krishnamurthy2021} study this problem in the contextual setting and obtain regret guarantees that depend on the number of corrupted rounds. For a known corruption budget $C$, \citet{Gupta2025} propose running $C+1$ copies of an algorithm for uncorrupted pricing and updating a single copy after each observation. This ensures that at least one copy receives only truthful feedback. Their reduction gives expected regret of order $\mathcal{O}((C+1)(d\log\log T+d\log d))$, which specializes to $\mathcal{O}((C+1)\log\log T)$ in one dimension. They also show that even in one dimension, no deterministic algorithm can guarantee $\mathcal{O}(C+\log\log T)$ regret. For cautious buyers, who may decline an affordable
offer but never buy above their valuation,
they obtain the guarantee
$\mathcal{O}(C+\log T)$.
\citet{KSCM26} extend the $\mathcal{O}(C+\log T)$ guarantee to one-dimensional pricing with corruptions in either direction. Their algorithm uses safety checks to detect inconsistencies and backtracks when a check fails. When $C$ is unknown, they obtain regret of order $\mathcal{O}(C+\log^2 T)$ with high probability through a randomized pricing strategy. In the contextual setting, \citet{CastiglioniStradi2026} obtain a regret bound of $\mathcal{O}(Cd+d^2\log T)$ for known $C$. They also show that, when $C$ is unknown, even a randomized algorithm cannot guarantee $\mathcal{O}(C)+o(\log^2 T)$ regret with high probability in one dimension. Our work instead provides the optimal regret for deterministic algorithms in one dimension when $C$ is known, including the intermediate regime in which $C$ grows with $T$ but remains sublogarithmic.

\begin{table}[t]
\centering
\small
\begin{tabular*}{\linewidth}{@{\extracolsep{\fill}}llll@{}}
\toprule
\textbf{Work} &
\textbf{Setting} &
\textbf{Regret} &
\textbf{Tight for} \\
\midrule

\citet{KleinbergLeighton2003} &
$C=0$, 1D &
$\Theta(\log\log T)$ &
$C=0$ \\

\citet{Krishnamurthy2021} &
Contextual ($d$) &
$\mathcal{O}((Cd^3+d)\log(dT))$ &
--- \\

\citet{Gupta2025} &
Contextual ($d$) &
$\mathcal{O}((C+1)d\log(d\log T))$ &
$C=\mathcal{O}(1)$ \\

\citet{KSCM26} &
1D &
$\mathcal{O}(C+\log T)$ &
$C=\Omega(\log T)$ \\

\citet{CastiglioniStradi2026} &
Contextual ($d$) &
$\mathcal{O}(Cd+d^2\log T)$ &
$C=\Omega(\log T)$ \\

\midrule

\textbf{This work} &
\textbf{1D} &
$\displaystyle\Theta\left(
C+\frac{(C+1)\log\log T}
{\log(C+2)}
\right)$ &
\textbf{All $C$} \\

\bottomrule
\end{tabular*}
\caption{\small Regret bounds for dynamic pricing with
adversarial corruptions. Contextual results apply
in dimension $d$, including the non-contextual
case $d=1$. For the corrupted settings, we compare
guarantees in the known-budget regime.}
\label{tab:pricing-bounds}
\end{table}
In Table~\ref{tab:pricing-bounds}, we summarize our results with existing ones in dynamic pricing.

\paragraph{Online product design}
\citet{EmamjomehZadeh2021} introduce an online product design problem in which the seller chooses both a product configuration and a price, and observes whether the buyer accepts the offer. They study both discrete sets of products and more general sets of feasible feature vectors. Our work concerns their setting with $n$ independent products, each with its own unknown valuation. In such a setting, observing that a product
does not lead to a sale provides information only
about that product, but every round is evaluated against the revenue obtainable from the most valuable product. Consequently, even an accurate estimate of one product's valuation can lead to substantial regret if another product is more valuable.
For independent products, \citet{EmamjomehZadeh2021} give two algorithms with different guarantees. The first synchronizes price exploration across products and achieves $\mathcal{O}(n\log\log T)$ regret. The second uses comparisons to find a product and a price whose revenue is within $1/T$ of the best product's valuation, yielding $\mathcal{O}(n+\log T)$ regret. They also show that, when $n=\Theta(\log\log T)$, every deterministic algorithm incurs $\Omega(n^2/\log n)$ regret in the worst case. This rules out a uniform $\mathcal{O}(n+\log\log T)$ guarantee and leaves open how the optimal regret depends jointly on $n$ and $T$.

\citet{Gupta2025} connect this lower bound to robust pricing by showing that any deterministic pricing guarantee for $C$ corruptions also holds for independent product design with $n=C+1$ products. We revisit the product-design construction providing a lower bound across the full range of $n$ and $T$, which we then transfer to robust pricing through their reduction.

\section{Online Product Design}

\label{sec:product-design}

We first consider the independent online product design problem of~\citet{EmamjomehZadeh2021}. In such a setting, a seller offers $n$ products over a horizon of $T$ rounds. Each product $i\in[n]$ has a fixed valuation $v_i\in[0,1)$, which is unknown to the seller. At each round $t\in[T]$, the seller chooses both a product $i_t\in[n]$ and a price $p_t\in[0,1]$ based on the purchase decisions observed in previous rounds. The buyer purchases the selected product if and only if its price does not exceed its valuation. Thus, the seller observes the binary feedback:
\[
    y_t=\ind{p_t\le v_{i_t}},
\]
and earns $p_t y_t$. Specifically, if the selected product does not lead to a sale,
the seller learns that $v_{i_t}<p_t$,
but obtains no information about whether
another product can be sold at the same price.

The seller's goal is to maximize the cumulative revenue $\sum_{t\in[T]} p_t y_t$ with respect to a benchmark that knows all $n$ valuations in advance. Such a benchmark selects a product with the highest valuation and posts that valuation as its price at every round, earning $\max_{i\in[n]}v_i$ per round. For clarity, in this section only, we use $R_T$ to denote regret associated to this product-design benchmark:
\[
    R_T=T\max_{i\in[n]}v_i-\sum_{t=1}^T p_t y_t.
\]
Thus, even when the seller makes a sale, it may incur regret both from pricing the selected product below its valuation and from selecting a product with a lower valuation than the best one.

\subsection{Algorithm}
\label{sec:product-design-algorithm}
In this section, we describe the algorithm we employ to obtain the optimal regret for the online product design problem. We provide the pseudocode in Algorithm~\ref{alg:product-design}.

\begin{algorithm2e}[!htp]
\small
\caption{Independent online product design}
\label{alg:product-design}
\LinesNumbered
\DontPrintSemicolon
\KwIn{Horizon $T$, number of products $n$}
$\varepsilon\gets 1/T$, $t\gets 0$\;
$a\gets 0$, $\mathbf b\gets(1,\ldots,1)$, $k\gets 1$\;
\While{$t<T$}{
    $S\gets\{j\in[n]:b_j>a+\varepsilon\}$\;
    \eIf{$S=\emptyset$}{
        Offer product $k$ at price $a$ for the remaining $T-t$ rounds\;
        $t\gets T$\;
    }{
        $(a,\mathbf b,t)\gets\textsc{ExploreBlock}(a,\mathbf b,S,t)$\;
        \If{a sale occurred during the block}{
            $k\gets$ the index of the product sold during the block\;
        }
    }
}
\end{algorithm2e}

The algorithm maintains a common price $a$ such that posting it would lead to a sale for at least one product, together with an upper bound $b_i$ on the valuation $v_i$ of each product $i\in[n]$. The seller also records the index $k$ of a product that can be sold at $a$, so that it can always obtain revenue $a$ by offering product $k$. Initially, we set $a=0$ and $b_i=1$ for every $i\in[n]$. Since every product can be sold at zero, we may initialize $k=1$.

Let $\varepsilon=1/T$. We call a product $i$
\emph{active} if its upper bound $b_i$ exceeds
$a$ by more than $\varepsilon$, and
\emph{inactive} otherwise.
Once inactive, a product is never selected
for exploration again.
We define the set of active products as:
\[
    S=\{i\in[n]:b_i>a+\varepsilon\}.
\]
Whenever $S$ is nonempty, the algorithm runs an \emph{exploration block} on a single active product. If a sale occurs during the block, the seller updates $k$ to the index of the selected product, which can now be sold at price $a$. The algorithm then recomputes $S$ before starting the next block. Once $S$ is empty, every product satisfies $v_i\le b_i\le a+\varepsilon$, while product $k$ can be sold at $a$. The seller therefore offers product $k$ at price $a$ for all remaining rounds, incurring regret at most $\varepsilon$ per round.

\begin{figure}[!htp]
\centering
\begin{minipage}[c]{0.55\linewidth}
\centering
\begin{adjustbox}{max width=\linewidth}
\begin{tikzpicture}[
    x=1cm, y=1cm,
    every node/.style={font=\small},
    >={Stealth[length=2mm]}
]
    \def\xa{1.8}
    \def\xeps{2.5}
    \def\xbI{4.8}
    \def\xbII{6.8}
    \def\xbIII{8.8}

    \fill[green!20, opacity=0.25]
        (\xa,0.4) rectangle (\xeps,3.0);

    \draw[densely dashed, gray]
        (\xa,0.4) -- (\xa,3.0);
    \node[above left] at (\xa,3.0) {$a$};

    \draw[densely dashed, green!50!black]
        (\xeps,0.4) -- (\xeps,3.0);
    \node[above right, green!50!black]
        at (\xeps,1.9) {$a+\varepsilon$};

    \draw[line width=3pt, gray!50]
        (\xa,2.6) -- (\xbI,2.6);
    \draw[line width=3pt, gray!50]
        (\xa,1.7) -- (\xbII,1.7);
    \draw[line width=3pt, blue!70!black]
        (\xa,0.8) -- (\xbIII,0.8);

    \foreach \y in {2.6,1.7,0.8}
        \fill (\xa,\y) circle (1.6pt);
    \fill (\xbI,2.6) circle (1.6pt);
    \fill (\xbII,1.7) circle (1.6pt);
    \fill[blue!70!black]
        (\xbIII,0.8) circle (1.8pt);

    \node[left] at (\xa,2.6) {Product $1$};
    \node[left] at (\xa,1.7) {Product $2$};
    \node[left] at (\xa,0.8) {Product $3$};
    \node[right] at (\xbI,2.6) {$b_1$};
    \node[right] at (\xbII,1.7) {$b_2$};
    \node[right,blue!70!black]
        at (\xbIII,0.8) {$b_3$};

    \draw[<->,red!95]
        (\xa,3.08) -- node[above] {$m$} (\xbI,3.08);
    \draw[<->,blue!70!black]
        (\xa,0.32) -- node[below] {$M$} (\xbIII,0.32);
\end{tikzpicture}
\end{adjustbox}
\end{minipage}
\hfill
\begin{minipage}[c]{0.43\linewidth}
\caption{\small An exploration block with three active
products. The shaded region indicates the
precision $\varepsilon$. Products with
$b_i\leq a+\varepsilon$ become \emph{inactive}.
The algorithm selects product $3$, which has the
largest upper bound. The smallest gap $m=b_1-a$
and the largest gap $M=b_3-a$ leads to the price
increment $\phi=mM/2$.}
\label{fig:exploration-block}
\end{minipage}
\end{figure}
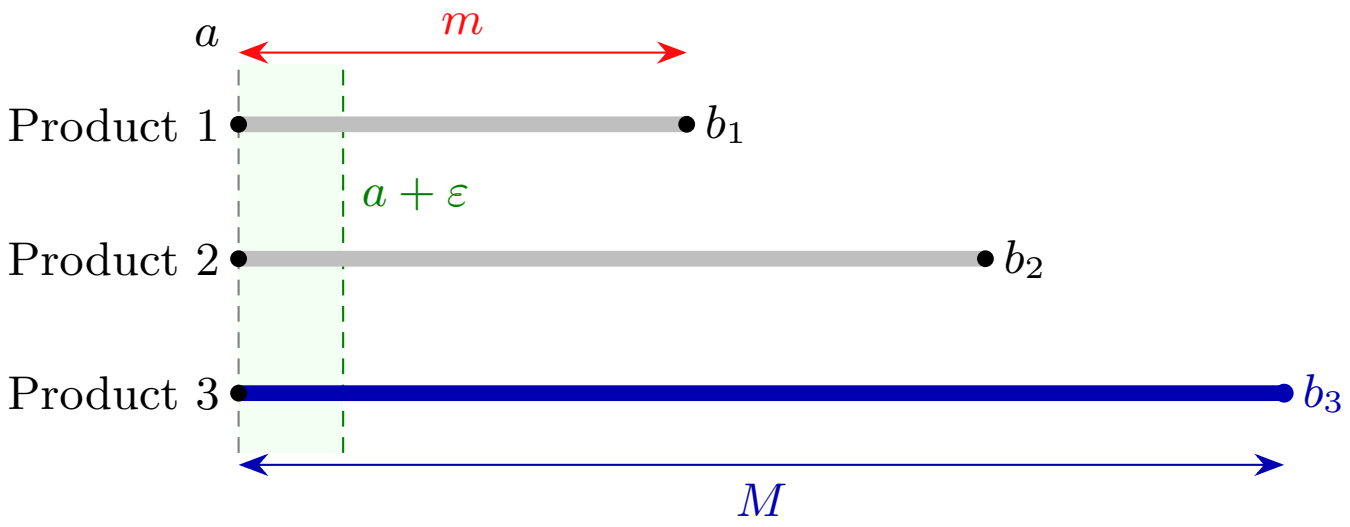

\paragraph{Exploration block}
In Algorithm~\ref{alg:explore-block}, we provide the exploration procedure which we now describe. At the start of a block, the algorithm selects a product $i\in S$ with the largest upper bound $b_i$, breaking ties by choosing the smallest index. To choose how quickly to raise the price of this product, it computes the smallest and largest gaps between the current price $a$ and the active upper bounds:
\[
    m=\min_{j\in S} \,(b_j-a),
    \qquad
    M=\max_{j\in S} \,(b_j-a).
\]
The two gaps play different roles. At the start of the block, the highest product valuation is at most $a+M$. Hence, any sale at a price above the initial value of $a$ incurs regret at most $M$. Differently, the smaller gap $m$ represents how far the seller needs to raise $a$ before at least one product becomes inactive. Thus, choosing an increment $\phi=mM/2$ allows the seller to cover that distance in at most $\lceil 2/M\rceil$ sales. Thanks to this choice, even when a block contains many sales, their total regret remains bounded by a constant. Figure~\ref{fig:exploration-block} illustrates the choice of $m$ and $M$.

We remark that, throughout the block, the set $S$, the selected index $i$, and the increment $\phi$ remain fixed. At each round, the seller offers product $i$ at price:
\[
    p=\min\left\{
        a+\phi,\,
        \min_{j\in S}b_j-\frac{\varepsilon}{2}
    \right\}.
\]
Then, if $p$ leads to a sale, the seller sets $a\gets p$ and continues exploring the same product unless this update makes some product in $S$ inactive. In particular, if the buyer buys at the capped price $\min_{j\in S}b_j-\varepsilon/2$, the smallest upper bound in $S$ lies only $\varepsilon/2$ above the new price $a$, and the block ends. If the product does not sell, the seller learns that $v_i<p$, sets $b_i\gets p$, and immediately ends the block.

We finally underline that we will use the same exploration procedure in the robust pricing section, \emph{substituting} $y_t$ with the robust pricing feedback $\sigma_t$.

\begin{algorithm2e}[!htp]
\small
\caption{Exploration block}
\label{alg:explore-block}
\LinesNumbered
\DontPrintSemicolon
\SetKwProg{Fn}{Function}{}{}
\Fn{\textsc{ExploreBlock}$(a,\mathbf b,S,t)$}{
    Choose $i\in\operatorname*{arg\,max}_{j\in S} b_j$
    (smallest index on ties)\;
    $m\gets\min_{j\in S}(b_j-a)$, $M\gets\max_{j\in S}(b_j-a)$\;
    $\phi\gets mM/2$\;
\While{$t<T$}{
    $t\gets t+1$\;
    Post $p\gets\min\{a+\phi,\,\min_{j\in S}b_j-\varepsilon/2\}$ for product $i$\;
    Observe $y_t$\;
    \If{$y_t=0$}{
        $b_i\gets p$\;
        \Return{$(a,\mathbf b,t)$}\;
    }
    $a\gets p$\;
    \If{$\min_{j\in S}(b_j-a)\le\varepsilon$}{
        \Return{$(a,\mathbf b,t)$}\;
    }
}
\Return{$(a,\mathbf b,t)$}\;
}
\end{algorithm2e}

\subsection{Theoretical Guarantees}
In this section, we provide the theoretical guarantees of Algorithm~\ref{alg:product-design}.
We start by bounding the number of exploration blocks. This is done in the following lemma.
\begin{lemma}
\label{lem:core-depth}
The number of exploration blocks completed by
Algorithm~\ref{alg:product-design} is at most:
\[
    Q(T,n):=
    4n+\frac{2n}{\log(n+1)}
    \log\left(\frac{\log(2T)}{\log 2}\right).
\]
\end{lemma}

The key idea is that reducing the gap of one product
accelerates the exploration of the others.
Indeed, a block ending with $y_t=0$ reduces the
largest gap $M$ to at most $mM/2$, exploiting
the smallest active gap $m$.
To understand how these reductions accumulate,
we measure the precision of each active product
as $\log(2/(b_i-a))$.
Each such block replaces the smallest precision
among the active products with a value at least
as large as the sum of the smallest and largest
active precisions.
Recall that a product remains active only as long
as its precision is below $\log(2T)$.
Thus, to bound the number of exploration blocks,
we study how quickly the precisions must increase.
Suppose for the moment that no product becomes
inactive. Each block increases the precision
of the least precise product beyond the current
maximum, while all other precisions can only
increase. Thus, after $n$ blocks, even the least
precise product is at least as precise as the
most precise one was initially.
Each of the next $n$ blocks therefore increases
the maximum precision by at least its initial value.
Thus, every $2n$ blocks multiply the maximum
precision by at least $n+1$.
Interestingly, while having more products increases
the number of blocks needed to achieve this progress,
it also increases the multiplicative gain in precision.
Since the maximum precision starts at $\log 2$
and must remain below $\log(2T)$, it can grow
by a multiplicative factor of $n+1$ at most
$\log_{n+1}(\log(2T)/\log 2)$ times.
This explains the factor $\log(n+1)$ in the
denominator of $Q(T,n)$.
The main difficulty is that a product becoming
inactive may remove the largest precision.
In the proof of Appendix~\ref{app:core-depth}, we show
how to recover the same growth argument
by canceling at most $n$ updates in an auxiliary
sequence.

We are now ready to establish the regret guarantee
of Algorithm~\ref{alg:product-design}.

\begin{theorem}
\label{lem:product-upper}
For every $T\ge2$ and $1\le n\le T+1$,
Algorithm~\ref{alg:product-design} attains:
\[
R_T
=\mathcal{O}\left(
n+\frac{n\log\log T}{\log(n+1)}
\right).
\]
\end{theorem}
Intuitively, we prove the result by showing that each exploration
block incurs constant regret.
Indeed, at the beginning of each block,
it holds $\max_i v_i\le a+M$, so each sale incurs
regret at most $M$.
Since each sale increases $a$ by $\phi=mM/2$
unless the price is capped, in which case
the block ends, there are at most
$\lceil m/\phi\rceil=\lceil 2/M\rceil$ sales.
Accounting for at most one round without a sale, the
regret of each block is therefore at most:
\[
    \left\lceil\frac{2}{M}\right\rceil M+1
    \le 4.
\]
The result then follows from
Lemma~\ref{lem:core-depth}, since at most
one block remains unfinished and the total
regret once $S$ becomes empty is at most
$T\varepsilon=1$.
The full proof is deferred to
Appendix~\ref{app:product-upper}.

We finally remark that the result in Theorem~\ref{lem:product-upper} improves on both upper bounds of~\citet{EmamjomehZadeh2021}, which are of order $\mathcal{O}(n\log\log T)$ and $\mathcal{O}(n+\log T)$, when $n$ depends on $T$ but it is of order $n=o(\log T)$.

\subsection{Lower Bound}

We revisit the adversarial construction
of~\citet{EmamjomehZadeh2021}, who consider
the particular regime $T=2^{2^n}$ to rule out
a regret bound of $\mathcal{O}(n+\log\log T)$.
We exploit their construction to derive a
lower bound without imposing any particular
relation between $n$ and $T$.
Their construction proceeds in cycles, each
forcing $n$ rounds without a sale unless
sufficiently large regret has already been
incurred through underpricing.
The key term in their bound on the number
of rounds needed to force regret $n\eta$
is $(4n\eta)^{(n+1)^{\eta-1}}$, where
$\eta$ denotes the number of cycles.
Interestingly, the exponent grows by a
factor of $n+1$ with each additional cycle,
mirroring the growth of precision in
Lemma~\ref{lem:core-depth}.
Taking two logarithms suggests choosing
$\eta$ of order $\log\log T/\log(n+1)$,
yielding the following matching lower bound.
\begin{theorem}
\label{cor:product-lower}
Every deterministic algorithm for online product design incurs worst-case regret:
\[
R_T
=\Omega\left(
n+\frac{n\log\log T}{\log(n+1)}
\right).
\]
\end{theorem}
The proof is deferred to Appendix~\ref{app:product-lower}.

Together, Theorems~\ref{lem:product-upper}
and~\ref{cor:product-lower} establish
the minimax regret for online independent product design, thus resolving the problem left open by~\citet{EmamjomehZadeh2021} for this setting.

\section{Robust Pricing}

\label{sec:preliminaries}

We now switch our attention to robust pricing, where a seller repeatedly offers a single good to a sequence of buyers over a horizon of $T$ rounds. All buyers share a common valuation $v\in[0,1)$, which is unknown to the seller. At each round $t\in[T]$, the seller posts a price $p_t\in[0,1]$. A truthful buyer purchases the good if and only if the posted price is at most $v$. Thus, the truthful purchase decision at round $t$ is:
\[
    y_t=\ind{p_t\le v}.
\]
We allow an adaptive adversary to corrupt purchase decisions in up to $C$ rounds. At each round $t\in[T]$, the adversary may use the history of prices and purchase decisions up to round $t-1$, together with the current price $p_t$, to decide whether to corrupt the buyer's response. Corruptions may occur in either direction.
In particular, the adversary may prevent a
sale when $p_t\le v$ or induce a sale
when $p_t>v$. Let $\sigma_t\in\{0,1\}$ denote the purchase decision observed by the seller, where $\sigma_t=1$ indicates a sale. The corruption budget imposes the following constraint:
\[
    \sum_{t=1}^T \ind{\sigma_t\neq y_t}\le C.
\]
In this work, we consider deterministic pricing algorithms. Furthermore, the seller knows $T$ and $C$ in advance and chooses each price $p_t$ based on the prices posted and the responses observed in previous rounds, without observing whether a particular response is corrupted.

The seller earns $p_t$ whenever a sale occurs, so the revenue collected at round $t$ is $p_t\sigma_t$. We compare the seller's cumulative revenue with that of a benchmark that knows $v$ and faces truthful buyers. This benchmark posts the price $v$ at every round and earns total revenue $Tv$. Accordingly, we define the cumulative regret as
$
    R_T=Tv-\sum_{t=1}^T p_t\sigma_t.
$

\subsection{Algorithm}

\label{sec:algorithm}

We now show how to exploit the exploration procedure developed in Section~\ref{sec:product-design} to obtain a deterministic algorithm for robust pricing. Recall that the regret analysis of Algorithm~\ref{alg:product-design} relies on two main ingredients: $(i)$ the number of exploration blocks is bounded by $Q(T,n)$, and $(ii)$ each exploration block incurs constant regret. Since the first result, provided in Lemma~\ref{lem:core-depth},
holds for any sequence of binary responses, we can reuse the same
exploration procedure in the robust pricing setting. The main challenge is then to control the
regret incurred by the seller, since corruptions
may invalidate the information collected during
exploration.
In particular, a corrupted observation may
lead the seller to either underestimate the
valuation $v$ by decreasing an upper bound
below $v$, or overestimate it by increasing
the price $a$ above $v$.
We address these two issues separately.

\paragraph{Virtual upper bounds}
To handle corruptions of the first type, we employ the exploration procedure in Algorithm~\ref{alg:explore-block} with $n=C+1$. Specifically, the seller maintains $C+1$ \emph{virtual upper bounds} $b_1,\ldots,b_{C+1}$ on the same unknown valuation $v$, together with a common price $a$. As in Section~\ref{sec:product-design}, we initialize $a=0$, $b_i=1$ for every $i\in[n]$, and $\varepsilon=1/T$. Thus, we have the following set of active virtual upper bounds:
\[
    S=\{i\in[n]:b_i>a+\varepsilon\}.
\]
The exploration procedure works exactly as in Algorithm~\ref{alg:explore-block}, with the following interpretation. The seller always offers the same good, and the index $i$ selected at the beginning of each block determines which virtual upper bound to update if the good does not sell. Moreover, the algorithm employs the observed feedback $\sigma_t$ in place of $y_t$.

The intuition behind maintaining $C+1$ virtual upper bounds is straightforward. Whenever $\sigma_t=0$ during exploration, the algorithm updates a single upper bound $b_i\gets p_t$. Since the adversary can corrupt at most $C$ observations, there always exists at least one virtual upper bound $b_j$ that has never been updated using a corrupted observation. Consequently, at least one of the $C+1$ virtual upper bounds satisfies $b_j\ge v$ throughout the execution of the algorithm.
Interestingly, maintaining multiple virtual
upper bounds also allows us to exploit the
same acceleration in exploration observed
in Section~\ref{sec:product-design},
which accounts for the factor $\log(C+2)$
in the denominator of our regret bound.

\paragraph{Safety checks and backtracking}
It remains to address corruptions of the second type. Recall that, in online product design, whenever a product sells at price $p_t$, the seller can increase $a$ to $p_t$ knowing that the same product will sell again at this price. In robust pricing, a single corrupted observation $\sigma_t=1$ at a price $p_t>v$ may lead the algorithm to set $a>v$. Since the exploration procedure only increases $a$, all subsequent prices would exceed the true valuation, potentially leading to linear regret.
To overcome this issue, we adapt the safety checks and backtracking procedure of \citet{KSCM26}. Specifically, before starting each exploration block, the seller posts the current price $a$ as a \emph{safety check}. If $\sigma_t=1$, the algorithm saves the current values of $a$ and $\mathbf b=(b_1,\ldots,b_n)$ and proceeds with the exploration block. If $\sigma_t=0$, either $a>v$ or the check itself has been corrupted. The seller cannot tell these two cases apart, so in both of them the algorithm performs a \emph{rollback}, restoring $a$ and all the virtual upper bounds to the values they had at the beginning of the most recent exploration block.

To implement this procedure, the algorithm maintains a stack $\mathcal H$, initially empty. Before each exploration block, the algorithm pushes the pair $(a,\mathbf b)$ onto $\mathcal H$. Whenever a safety check fails, the algorithm pops the most recently saved pair from $\mathcal H$ and restores its values. If the stack is empty, the algorithm simply repeats the safety check at the initial price $a=0$.
Finally, when $S=\emptyset$, the seller repeatedly posts price $a$. Each of these rounds also serves as a safety check, so the algorithm may still perform a rollback and resume exploration.

Algorithm~\ref{alg:robust-pricing} provides the pseudocode of the entire procedure.

\begin{algorithm2e}[!htp]
\small
\caption{Deterministic robust pricing}
\label{alg:robust-pricing}
\LinesNumbered
\DontPrintSemicolon
\KwIn{Horizon $T$, corruption $C$}
$n\gets C+1$, $\varepsilon\gets1/T$, $t\gets0$\;
$a\gets0$, $\mathbf b\gets(1,\ldots,1)$, $\mathcal H\gets\emptyset$\;
\While{$t<T$}{
    $t\gets t+1$\;
    Post $p_t=a$ and observe $\sigma_t$\tcp*[r]{Safety check}
    \eIf{$\sigma_t=0$}{
        \If{$\mathcal H\neq\emptyset$}{
            $(a,\mathbf b)\gets$ \textsc{Pop}$(\mathcal H)$\tcp*[r]{Rollback}
        }
    }{
        $S\gets\{j\in[n]:b_j>a+\varepsilon\}$\;
        \If{$S\neq\emptyset$ \textbf{and} $t<T$}{
            \textsc{Push}$(\mathcal H,(a,\mathbf b))$\;
            $(a,\mathbf b,t)\gets$ \textsc{ExploreBlock}$(a,\mathbf b,S,t)$\;
        }
    }
}
\end{algorithm2e}

\subsection{Upper Bound}

\label{sec:upper-bound}

We now provide the regret analysis of Algorithm~\ref{alg:robust-pricing}. Recall that, in Section~\ref{sec:product-design}, we obtain our regret guarantee by bounding $(i)$ the number of exploration blocks and $(ii)$ the regret incurred within each block. We follow a similar approach here, with the additional difficulty that corrupted observations may mislead the exploration procedure and cause the algorithm to revisit previously explored prices.

We start by showing that, throughout the execution of the algorithm, at least one of the $C+1$ virtual upper bounds remains a valid upper bound on the unknown valuation $v$. Moreover, we show that at most $C$ safety
checks fail, implying that the algorithm
performs at most $C$ rollbacks.

\Needspace{6\baselineskip}
\begin{lemma}
\label{lem:robustness}
At any round of Algorithm~\ref{alg:robust-pricing}, letting $S=\{i\in[n]:b_i>a+\varepsilon\}$, the following holds:
\begin{enumerate}[(i)]
    \item If $S\neq\emptyset$, then $v\le\max_{i\in S}b_i$.
    \item If $S=\emptyset$, then $v-a\le\varepsilon$.
\end{enumerate}
Moreover, the total number of failed safety checks is at most $C$.
\end{lemma}
The first two claims follow from the fact that
at least one of the $C+1$ virtual upper bounds
is never updated using a corrupted observation.
To bound the number of failed safety checks,
we associate each of them with a distinct
corruption.
Indeed, if $a\le v$, the failed safety check
itself must be corrupted.
Otherwise, the exploration block being undone
must either have raised $a$ above $v$ through
a corrupted sale or have started with $a>v$,
in which case its preceding successful safety
check must have been corrupted.
Since each block can be undone at most once,
these corruptions are distinct.
The full proof is deferred to
Appendix~\ref{app:robustness}.

We now turn to bounding the regret incurred within each exploration block. Recall that, in the independent online product design setting, the regret of each block is at most $4$. In the following lemma, we show that we can recover the same guarantee in the presence of corruptions, with an additional regret of at most $1$ due to the safety check preceding each block.

\begin{lemma}
\label{lem:block-regret}
Each completed exploration block of Algorithm~\ref{alg:robust-pricing}, including its preceding safety check, incurs regret at most $5$. Similarly, an unfinished exploration block, including its preceding safety check, incurs regret at most $4$.
\end{lemma}

To prove the result we notice that Lemma~\ref{lem:robustness}
still guarantees $v\le a+M$ at the beginning
of each exploration block. Thus, each sale incurs
regret at most $M$, and the same argument as in
the proof of Theorem~\ref{lem:product-upper}
bounds the regret of the block by $4$.
The preceding safety check contributes at most
one additional unit of regret.
The full proof is deferred to
Appendix~\ref{app:block-regret}.

Given the previous results, it remains to bound the number of exploration blocks performed by Algorithm~\ref{alg:robust-pricing}. The main difficulty in directly applying Lemma~\ref{lem:core-depth} is that a rollback may restore previously explored virtual upper bounds, allowing the algorithm to repeat part of the exploration procedure. However, Lemma~\ref{lem:robustness} guarantees that this can happen at most $C$ times. Combining these observations, we obtain the following result, whose proof is deferred to
Appendix~\ref{app:pricing-upper}.

\begin{theorem}
\label{lem:pricing-upper}
For every $T\ge 2$ and known corruption $0\le C\le T$, Algorithm~\ref{alg:robust-pricing} attains:
\[
    R_T=\mathcal{O}\left(
        C+\frac{(C+1)\log\log T}
        {\log(C+2)}
    \right).
\]
\end{theorem}

\subsection{Lower Bound}

\label{sec:lower-bound}

We now show that the regret guarantee of Algorithm~\ref{alg:robust-pricing} is optimal up to constant factors. To do so, we exploit once again the connection between robust pricing and independent online product design. In particular, we show that the lower bound established in Theorem~\ref{cor:product-lower} for $n$ independent products translates into a lower bound for robust pricing with $C=n-1$ corruptions.

\begin{theorem}
\label{cor:pricing-lower}
Every deterministic algorithm for dynamic pricing incurs worst-case regret:
\[
    R_T=\Omega\left(
        C+\frac{(C+1)\log\log T}
        {\log(C+2)}
    \right).
\]
\end{theorem}

Together with Theorem~\ref{lem:pricing-upper},
this establishes the minimax regret for robust pricing, resolving the problem left open by~\citet{Gupta2025} and~\citet{KSCM26}.

\section{Discussion and Future Work}

In this paper, we characterize the minimax regret
of deterministic algorithms for both independent
online product design and robust pricing with a
known corruption budget.

Although deterministic algorithms are particularly
appealing in pricing applications, as they provide
worst-case guarantees on the revenue obtained by
the seller in every execution, an interesting
direction for future work is to understand whether
randomization can improve the regret guarantees
established in this paper.
Indeed, our lower bound for independent online
product design relies on constructing a valuation
vector that depends on the sequence of products
and prices selected by the algorithm. When the
algorithm is randomized, different realizations
of its internal randomness may lead to different
valuation vectors. Thus, our lower bounds do not
rule out the possibility of achieving a smaller
expected regret in either setting.

\section*{Acknowledgements}
Kalana K.~Kalupahana and Bart P.G.~van Parys gratefully acknowledge funding from NWO Vidi grant VI.Vidi.243.021.

\section*{AI Usage}
We used ChatGPT (OpenAI) and Claude (Anthropic)
to explore proof strategies, to generate figures
and to polish the writing. The authors verified
all the results and proofs and take full
responsibility for their correctness.

\bibliographystyle{alphaurl}
{\small\bibliography{references}}

\clearpage

\appendix

\section{Additional Related Work}

\paragraph{Binary search with erroneous answers}
Robust pricing is closely related to binary
search with erroneous answers, a classical
problem studied by~\citet{Rivest1980}.
In this setting, the learner aims to identify
an unknown value using as few comparisons as
possible, when up to $C$ answers may be
incorrect.
Interestingly, \citet[Theorem~3]{Rivest1980}
establish an equivalence between search with
up to $C$ one-sided errors and a problem
studied by~\citet{Gal1978}.
Given $C+1$ strictly increasing functions,
the goal is to locate their smallest root
by querying the sign of one function at a time.
Denoting by $r_i$ the root of function $i$
and setting $v_i=1-r_i$, locating the smallest
root amounts to estimating the largest
valuation.
This provides an early connection between
search with one-sided errors and independent
online product design, albeit with a different
performance measure.
A related problem is studied
by~\citet{KirkpatrickGao1990}, who show that
the maximum of $n$ integers drawn from a finite
universe of size $N$ can be determined using
$\mathcal{O}(n+\log N)$ threshold comparisons.
Their algorithm is employed
by~\citet{EmamjomehZadeh2021} to obtain a
regret bound of $\mathcal{O}(n+\log T)$ for
independent online product design and
by~\citet{Gupta2025} to obtain a regret bound
of $\mathcal{O}(C+\log T)$ for cautious buyers.

\paragraph{Corruption-robust contextual search}
Another closely related problem is contextual
search with adversarial corruptions, studied
by~\citet{Krishnamurthy2021,Leme2022}.
In this setting, the learner repeatedly
predicts an unknown linear function evaluated
at a given context and observes binary feedback
indicating whether the prediction exceeds
the target value.
To cope with corrupted feedback,
\citet{Leme2022} maintain a probability density
over the possible values of the unknown
parameter. An observation inconsistent with
a candidate parameter can decrease its weight
while keeping it under consideration.
For the $\varepsilon$-ball loss, which penalizes
predictions whose distance from the target
is at least $\varepsilon$, they obtain a tight
bound of $\mathcal{O}(C+d\log(1/\varepsilon))$.
For the absolute loss, they obtain a bound
of $\mathcal{O}(C+d\log T)$.
In pricing, however, even an arbitrarily
accurate estimate of the valuation may lead
to linear regret.
For instance, consider an uncorrupted setting
with valuation $v=1/2$ and the two prices
$v-1/(2T)$ and $v+1/(2T)$.
Both prices incur the same absolute loss
and zero $\varepsilon$-ball loss for
$\varepsilon=1/T$.
However, repeatedly posting the former price
incurs cumulative regret $1/2$, while posting
the latter incurs cumulative regret $T/2$.
This asymmetry explains why controlling the
accuracy of the estimate alone is insufficient
to guarantee low regret in pricing.
A more general valuation model is considered
by~\citet{Mao2018}, who study contextual
pricing when the valuation is an unknown
Lipschitz function of the context.
Even in the absence of corruptions, they
establish a minimax regret of
$\Theta(T^{d/(d+1)})$ for unit Lipschitz
constant.
\citet{Zuo2024} extends this setting to
adversarially corrupted binary feedback.
For a known corruption budget $C$, the
proposed algorithm achieves a cumulative
pricing loss of order
$\widetilde{\mathcal{O}}(T^{d/(d+1)}+\sqrt{CT})$.
Interestingly, the lower bound of
$\Omega(\sqrt{CT})$ established in
\citet[Theorem~18]{Zuo2024} already holds
for constant valuation functions.
However, this lower bound assumes a corruption
budget that holds in expectation, whereas
our setting requires at most $C$ corruptions
in every realization.

\paragraph{Strategic buyers}
Another source of unreliable purchase decisions
arises when buyers behave strategically.
For instance, a buyer may decline an affordable
offer in the hope of facing lower prices in
subsequent rounds.
\citet{Amin2013} and \citet{Drutsa2018}
study repeated posted-price auctions in which
a strategic buyer seeks to maximize their
cumulative discounted surplus.
More recently, \citet{Huh2026} study contextual
pricing with multiple strategic buyers and
provide regret guarantees that hold across
all Nash equilibria.
In our setting, the seller must tolerate up
to $C$ arbitrary deviations from truthful
purchase decisions, regardless of the buyers'
incentives.

\paragraph{Heterogeneous buyers and non-stationary valuations}
\citet{CesaBianchi2019} study dynamic pricing
when buyers' valuations are drawn from an
unknown distribution with finite support.
For this setting, \citet{Bacchiocchi2025}
and \citet{Lykouris2025} independently
remove the dependence of the regret bound
on the spacing between valuations.
The latter also study heterogeneous buyers
in the contextual setting.

In these models, buyers' valuations may vary
across rounds even though the underlying
distribution remains fixed.
\citet{Feng2026} study a non-stationary
setting where the underlying valuation
parameter may itself change over time subject
to a total variation budget.

\section{Omitted Proofs of Section~\ref{sec:product-design}}
In this section, we provide the omitted proofs for the online product design problem.

\subsection{Proof of Lemma~\ref{lem:core-depth}}
\label{app:core-depth}

\begin{proof}
Recall that an exploration block terminates either when $(i)$ the selected product does not sell, namely $y_t=0$, or $(ii)$ the selected product sells, namely $y_t=1$, and at least one product becomes inactive. Bounding the number of blocks of the second type is straightforward. Indeed, since each product becomes inactive at most once, there are at most $n$ such blocks. Thus, it remains to bound the number of blocks ending with $y_t=0$.

\medskip
\noindent\emph{Evolution of the precisions.}
For each active product $i$, we refer to the quantity $\log(2/(b_i-a))$ as its \emph{precision}. Initially, since $b_i=1$ and $a=0$ for every $i\in[n]$, all products have precision $\log 2$. Moreover, recall that a product $i$ is active as long as $b_i-a>1/T$. Hence, the precision of every active product satisfies:
\[
    \log\left(\frac{2}{b_i-a}\right)<\log(2T).
\]

Consider now an exploration block ending with $y_t=0$, and let $m$ and $M$ denote the smallest and largest active gaps at the beginning of the block, respectively. Recall that Algorithm~\ref{alg:explore-block} selects the product $i$ with the largest gap $M$, which corresponds to the product with the smallest precision $\log(2/M)$. Similarly, the product with the smallest gap $m$ has the largest precision $\log(2/m)$.

Since the block ends with $y_t=0$, the algorithm sets $b_i\gets p_t$, reducing the gap $b_i-a$ of the selected product to at most $\phi=mM/2$. Consequently, the precision of product $i$ at the end of the block satisfies:
\[
    \log\left(\frac{2}{b_i-a}\right)
    \ge\log\left(\frac{2}{\phi}\right)
    =\log\left(\frac{2}{mM/2}\right)
    =\log\left(\frac{2}{m}\right)
    +\log\left(\frac{2}{M}\right).
\]
Thus, the new precision of the selected product is at least the sum of the smallest and largest precisions at the beginning of the block. Moreover, since $p_t$ is strictly smaller than every other active upper bound, product $i$ has the largest precision immediately after the update. Finally, the precisions of all other active products can only increase, since their upper bounds remain fixed while $a$ can only increase.

\medskip
\noindent\emph{Construction of the auxiliary list.}
To keep track of the evolution of the precisions, we maintain an auxiliary list of values sorted in increasing order. Initially, the list contains $n$ copies of $\log 2$. We perform the following two operations:
\begin{itemize}
    \item \textbf{Update.} Whenever an exploration block ends with $y_t=0$, we replace the smallest entry of the list with the sum of its smallest and largest entries.

    \item \textbf{Removal.} Whenever a product becomes inactive, we remove the largest entry of the list.
\end{itemize}
If an update makes the selected product inactive, we perform the update followed by a removal. Similarly, if several products become inactive in the same round, we perform one removal for each of them.

Notice that, at the end of each block, every entry of the auxiliary list is at most the corresponding precision when the active products are sorted in increasing order of their precisions. Indeed, this holds at initialization, and the previous argument shows that an update preserves this property. Moreover, whenever a product becomes inactive, its precision is at least $\log(2T)$, while the precisions of all remaining active products are strictly smaller than $\log(2T)$. Thus, removing the largest entry from both lists preserves the property as well.

In particular, every entry of the auxiliary list at the end of each block is strictly smaller than $\log(2T)$. Furthermore, whenever an update inserts an entry greater than or equal to $\log(2T)$, the corresponding product becomes inactive, and the newly inserted entry is immediately removed.

\medskip
\noindent\emph{Accounting for products becoming inactive.}
The main difficulty in bounding the number of updates is that removing the largest entry may decrease the maximum of the list, potentially undoing the progress made by previous updates. To address this issue, we exploit the following two observations:
\begin{enumerate}[(i)]
    \item An update immediately followed by the removal of the largest entry is equivalent to simply removing the smallest entry of the original list. Indeed, the sum of the smallest and largest entries is always the new maximum, which is then immediately removed.

    \item Removing the smallest entry followed by the largest one gives the same list as removing the largest entry followed by the smallest one.
\end{enumerate}

We exploit these observations to eliminate all removals of the largest entry from the sequence of operations. Consider the first such removal. By observation (ii), we can move it backwards across any preceding removals of the smallest entry until it either immediately follows an update or reaches the beginning of the sequence. In the first case, by observation (i), we replace the two operations with a single removal of the smallest entry. In the second case, since all entries are initially equal to $\log 2$, removing the largest entry is equivalent to removing the smallest one.

Repeating this argument, we obtain a sequence consisting only of updates and removals of the smallest entry. Notice that each replacement preserves the list obtained at the end of the corresponding sequence of operations. Thus, every remaining update operates on exactly the same list as in the original sequence. Moreover, since each product becomes inactive at most once and each removal of the largest entry cancels at most one update, we cancel at most $n$ updates.

\medskip
\noindent\emph{Bounding the number of exploration blocks.}
We are now ready to bound the number of remaining updates. To do so, we show that every $2n$ consecutive updates increase the maximum of the list by a factor of at least $n+1$, regardless of the number of removals of the smallest entry occurring between them.

Consider any group of $2n$ consecutive updates. Notice that neither an update nor the removal of the smallest entry can decrease the maximum of the list as long as the list remains nonempty. We distinguish between the first and the last $n$ updates of the group.
\begin{enumerate}[(i)]
    \item \textbf{First $n$ updates.} Each update removes the smallest entry and inserts a value at least as large as the maximum at the beginning of the group. Since the list contains at most $n$ entries, after $n$ updates every entry smaller than this initial maximum has been removed. Hence, even the smallest entry of the list is now at least as large as the maximum at the beginning of the group.

    \item \textbf{Last $n$ updates.} Recall that each update replaces the smallest entry with the sum of the smallest and largest entries. Thus, each update increases the maximum by an amount equal to the smallest entry of the list. By the previous argument, this amount is at least the maximum at the beginning of the group.
\end{enumerate}

Consequently, during the last $n$ updates, the maximum increases by at least $n$ times its value at the beginning of the group. Overall, after $2n$ updates, the maximum is at least $n+1$ times its initial value.

Let $k$ denote the number of complete groups of $2n$ remaining updates. Since the maximum is initially equal to $\log 2$, after $2nk$ updates it is at least $(\log 2)(n+1)^k$. Recall that every remaining update inserts a value strictly smaller than $\log(2T)$, since any update violating this condition is immediately followed by a removal of the largest entry and is therefore cancelled. Hence, we have:
\[
    (\log 2)(n+1)^k<\log(2T),
\]
which implies:
\[
    k<
    \frac{\log\left(\frac{\log(2T)}{\log 2}\right)}
         {\log(n+1)}.
\]

Accounting for at most $2n-1$ additional updates that do not form a complete group, we obtain that the number of remaining updates is at most:
\[
    2n\left(
        1+
        \frac{\log\left(\frac{\log(2T)}{\log 2}\right)}
             {\log(n+1)}
    \right).
\]

Finally, recall that we cancel at most $n$ updates, each corresponding to an exploration block ending with $y_t=0$. Moreover, as observed at the beginning of the proof, there are at most $n$ exploration blocks ending with $y_t=1$. Combining these bounds, we obtain that the total number of completed exploration blocks is at most:
\[
    2n\left(
        1+
        \frac{\log\left(\frac{\log(2T)}{\log 2}\right)}
             {\log(n+1)}
    \right)+n+n
    =4n+
    \frac{2n}{\log(n+1)}
    \log\left(\frac{\log(2T)}{\log 2}\right)
    =Q(T,n).
\]
This concludes the proof.
\end{proof}

\subsection{Proof of Theorem~\ref{lem:product-upper}}
\label{app:product-upper}
\begin{proof}
We first observe that $b_i\ge v_i$ holds for every
product $i$ throughout the execution of the algorithm.
Indeed, initially $b_i=1>v_i$, and the
algorithm updates $b_i$ only when product
$i$ does not sell. In this case, $p_t>v_i$
and the algorithm sets $b_i\gets p_t$.
Consequently, at the beginning of each exploration
block, we have:
\[
    \max_i v_i\le\max_i b_i=a+M.
\]
Since $a$ never decreases, each sale during the
block incurs regret at most $M$.
Moreover, each sale increases $a$ by $\phi=mM/2$,
unless the price is capped, in which case
the block ends.
Thus, there are at most
$\lceil m/\phi\rceil=\lceil 2/M\rceil$
sales and at most one round with $y_t=0$.
Since $M\le 1$, the regret of each completed block is at most:
\[
    \left\lceil\frac{2}{M}\right\rceil M+1
    \le 2+M+1\le 4.
\]
By Lemma~\ref{lem:core-depth}, the algorithm completes at most $Q(T,n)$ blocks. Thus, the total regret from completed blocks is at most $4Q(T,n)$.
It remains to account for a possible unfinished block and for the rounds in which $S=\emptyset$. At most one block can be interrupted by the horizon $T$. Every round of this block results in a sale, since a round with $y_t=0$ would end the block. Its regret is therefore at most $\lceil 2/M\rceil M\le 3$. Once $S=\emptyset$, every product satisfies $v_i\le b_i\le a+\varepsilon$. The seller offers a product that sells at price $a$, so the regret in each remaining round is at most $\max_i v_i-a\le\varepsilon$. Over at most $T$ rounds, this contributes at most $T\varepsilon=1$.

Adding the regret from completed blocks, the possible unfinished block, and the rounds with $S=\emptyset$, we obtain:
\[
    R_T
    \le 4Q(T,n)+3+1
    =4Q(T,n)+4
    =\mathcal{O}\left(
        n+\frac{n\log(2+\log T)}{\log(n+1)}
    \right).
\]
This concludes the proof.
\end{proof}

\subsection{Proof of Theorem~\ref{cor:product-lower}}
\label{app:product-lower}

\begin{proof}
We build upon the adversarial construction of
\citet{EmamjomehZadeh2021}. In particular, we explicitly
keep track of the number of cycles required by their
construction to obtain a lower bound without imposing
any relation between $n$ and $T$.

\medskip
\noindent\emph{The adversarial construction.}
Fix any deterministic algorithm and consider, for the
moment, valuations in $[1,2)$. The adversary maintains
a common lower bound $a$ and an upper bound $b_i$ for
each product $i\in[n]$, initialized as $a=1$ and
$b_i=2$ for every $i\in[n]$.

At each round $t$, after observing the product $i_t$
and the price $p_t$ selected by the algorithm, the
adversary determines the purchase decision $y_t$.
If $y_t=1$, the adversary sets $a\gets\max\{a,p_t\}$,
while, if $y_t=0$, it sets
$b_{i_t}\gets\min\{b_{i_t},p_t\}$.
Notice that, as long as $a<b_i$ for every $i\in[n]$,
any valuation vector satisfying $v_i\in[a,b_i)$ for
every $i\in[n]$ is consistent with all the purchase
decisions observed so far.

Fix an integer $\eta\ge1$. The goal of the adversary
is to complete $\eta$ cycles, each consisting of $n$
stages. At the beginning of each cycle, the adversary
maintains a lower bound $h$ on the smallest gap
$\min_{i\in[n]}(b_i-a)$, with $h=1$ initially.
During stage $j\in[n]$, the adversary sets $y_t=1$
if and only if:
\[
    p_t-a<
    \frac{h}{2}
    \left(\frac{h}{2n\eta}\right)^j.
\]
Each stage ends at the first round $t$ in which
$y_t=0$.

Intuitively, the adversary forces the seller to either
sell the selected product at a price sufficiently
close to $a$ or incur regret at least $1$ by failing
to sell it.
The choice of $n$ stages per cycle follows
from the observation that each stage can
decrease the upper bound of at most one
product.
Thus, until the final round of the $n$-th
stage, at least one product retains its
upper bound from the beginning of the cycle,
allowing the adversary to penalize underpricing.
After $n$ stages, all upper bounds may have
decreased, and the adversary starts a new
cycle with a smaller value of $h$.

\medskip
\noindent\emph{Bounding the number of rounds.}
By Lemmas~6 and~7 of \citet{EmamjomehZadeh2021},
unless the adversary can already force regret at
least $n\eta$, each stage ends within $2n\eta/h$
rounds. Moreover, at the end of each cycle, the
smallest gap satisfies:
\[
    \min_{i\in[n]}(b_i-a)
    \ge\frac{h}{2}
    \left(\frac{h}{2n\eta}\right)^n.
\]
Thus, the adversary can start a new cycle by updating
$h\gets\frac{h}{2}(\frac{h}{2n\eta})^n$.

Since each cycle consists of $n$ stages, applying
Equation~(1) of \citet{EmamjomehZadeh2021} with
target regret $n\eta$, we obtain that the adversary
can complete $\eta$ cycles within at most:
\[
    2n^2\eta^2(4n\eta)^{(n+1)^{\eta-1}}
\]
rounds, unless the desired regret is already attained.

Recall that each stage ends with $y_t=0$ and that
all valuations are at least $1$. Thus, completing
$\eta$ cycles guarantees regret at least $n\eta$.
Moreover, since all intervals $[a,b_i)$ remain
nonempty, the adversary can select a fixed valuation
vector consistent with the entire sequence of
purchase decisions.

\medskip
\noindent\emph{Choosing the number of cycles.}
To see how many cycles can be completed within
$T$ rounds, observe that each additional cycle
multiplies the exponent in the above bound
by $n+1$. Thus, to keep the logarithm of this
bound below $\log T$, we choose $\eta$ to be
a sufficiently small constant fraction of
$\log\log T/\log(n+1)$.
Suppose first that $\log\log T\ge8$ and
$\log\log T/\log(n+1)\ge8$. We choose:
\[
    \eta=
    \left\lfloor
        \frac{\log\log T}{4\log(n+1)}
    \right\rfloor
    \ge
    \frac{\log\log T}{8\log(n+1)}.
\]
By the choice of $\eta$, we have
$(n+1)^{\eta-1}\le(\log T)^{1/4}$.
Moreover, under the above assumptions,
$\log(n\eta)\le\log\log T$ and
$\log(4n\eta)\le2\log\log T$.
Combining these inequalities, we obtain:
\[
\begin{aligned}
    &\log\left(
        2n^2\eta^2(4n\eta)^{(n+1)^{\eta-1}}
    \right)\\
    &\quad\le
    \log 2+2\log\log T
    +2(\log T)^{1/4}\log\log T\\
    &\quad<\log T.
\end{aligned}
\]
Thus, the adversary can force regret at least
$n\eta$ within $T$ rounds.

Finally, dividing all valuations and prices by $3$
places the valuations in $[1/3,2/3)\subset[0,1)$,
preserves all purchase decisions, and divides
the regret by the same factor. Hence, we obtain:
\[
    R_T
    \ge\frac{n\eta}{3}
    \ge\frac{n\log\log T}{24\log(n+1)}.
\]

It remains to consider the case in which
$\log\log T<8$ or $\log\log T/\log(n+1)<8$.
In this case,
$\frac{n\log(2+\log T)}{\log(n+1)}=\mathcal{O}(n)$,
and hence it is sufficient to establish a lower
bound of $\Omega(n)$.

For $n\ge2$, consider the first $n-1$ rounds of
the algorithm on an instance in which all valuations
are zero. Clearly, there exists at least one product
$i\in[n]$ that the algorithm never selects during
these rounds. Since the algorithm is deterministic,
setting $v_i=1/2$ while leaving all other valuations
unchanged preserves all the purchase decisions
observed during the first $n-1$ rounds. Thus, the
algorithm obtains zero revenue during these rounds,
while the optimal product has valuation $1/2$,
yielding regret at least $(n-1)/2=\Omega(n)$.

For $n=1$, setting $v_1=1/2$ if $p_1\le1/4$
and $v_1=1/4$ otherwise guarantees regret at
least $1/4$ in the first round.

Combining the two regimes, we obtain:
\[
    R_T=\Omega\left(
        n+\frac{n\log(2+\log T)}{\log(n+1)}
    \right).
\]
This concludes the proof.
\end{proof}

\section{Omitted Proofs of Section~\ref{sec:preliminaries}}

In this section, we provide the omitted proofs for the robust pricing problem.

\subsection{Proof of Lemma~\ref{lem:robustness}}
\label{app:robustness}

\begin{proof}
Recall that, whenever $\sigma_t=0$ during an
exploration block, Algorithm~\ref{alg:explore-block}
updates a single virtual upper bound by setting
$b_i\gets p_t$.
Since the adversary can corrupt at most $C$
observations and the algorithm maintains $C+1$
virtual upper bounds, there exists at least
one index $i^\star\in[n]$ for which
$b_{i^\star}$ is never updated using a
corrupted observation.

Initially, $b_{i^\star}=1\ge v$.
Moreover, every update of this upper bound
occurs at a price $p_t>v$, since the
corresponding observation is truthful.
Finally, a rollback simply restores a
previous value of $b_{i^\star}$.
Thus, throughout the execution of the
algorithm, we have:
\[
    v\le b_{i^\star}\le\max_{j\in[n]}b_j.
\]
If $S\neq\emptyset$, the largest virtual upper bound is necessarily active, which proves $(i)$. If $S=\emptyset$, every virtual upper bound satisfies $b_j\le a+\varepsilon$, implying $v\le a+\varepsilon$ and proving $(ii)$.

We now bound the number of failed safety checks by showing that each of them can be charged to a distinct corrupted observation. Consider a round $t$ in which the algorithm performs a safety check by posting $p_t=a$ and observes $\sigma_t=0$. We distinguish two cases depending on $a$:

\begin{itemize}
    \item \textbf{$a\le v$.} Since $p_t=a\le v$, the truthful purchase decision is $y_t=1$. Thus, the observation $\sigma_t=0$ is necessarily corrupted, and we charge the failed safety check to round $t$ itself. This case also accounts for all failed safety checks at the initial price $a=0$.

    \item \textbf{$a>v$.} Consider the exploration block that the algorithm undoes upon failing the safety check. If at the beginning of this block we had $a\le v$, then at least one observation during the block must have been corrupted. Indeed, the algorithm increases $a$ above $v$ only if it observes $\sigma_s=1$ at some price $p_s>v$. Otherwise, if $a>v$ already at the beginning of the block, the successful safety check immediately preceding the block must have been corrupted. In either case, we can charge the failed safety check to a corrupted observation occurring during the block or immediately before it.
\end{itemize}

Finally, notice that the first case charges corrupted observations with $\sigma_t=0$, while the second charges corrupted observations with $\sigma_t=1$. Moreover, each exploration block can be undone at most once, and different blocks have distinct preceding safety checks. Hence, all the corrupted observations to which we charge failed safety checks are distinct. Since the adversary can corrupt at most $C$ observations, this concludes the proof.
\end{proof}

\subsection{Proof of Lemma~\ref{lem:block-regret}}
\label{app:block-regret}

\begin{proof}
Fix an exploration block and let $a$ denote the price posted during the successful safety check preceding it. Moreover, let $m$ and $M$ denote the smallest and largest active gaps at the beginning of the block, respectively. By Lemma~\ref{lem:robustness}, we have:
\[
    v\le\max_{i\in S}b_i=a+M.
\]
Since every price $p_t$ posted during the block is at least $a$, whenever $\sigma_t=1$ the regret incurred at round $t$ is at most:
\[
    v-p_t\le v-a\le M.
\]
Notice that the same bound holds for the successful safety check preceding the block. Moreover, if $a>v$, every round with $\sigma_t=1$ contributes negative regret.

Following the same argument as in the proof of Theorem~\ref{lem:product-upper}, each round with $\sigma_t=1$ during exploration increases the current price by $\phi=mM/2$, unless the price is capped, in which case the block ends. Thus, the number of sales during the exploration block is at most:
\[
    \left\lceil\frac{m}{\phi}\right\rceil
    =\left\lceil\frac{2}{M}\right\rceil.
\]
Furthermore, the block contains at most one round with $\sigma_t=0$, since the exploration procedure terminates immediately after such an observation. The regret incurred in this round is at most $1$.

Combining the regret incurred during the safety check, the sales within the block, and the possible final round with $\sigma_t=0$, we obtain that the regret of a completed block is at most:
\[
    M+\left\lceil\frac{2}{M}\right\rceil M+1
    \le M+2+M+1
    \le 5,
\]
where the last inequality follows from $M\le1$.

Finally, if the horizon $T$ interrupts the exploration block, every round within the block satisfies $\sigma_t=1$. Hence, its regret, including the preceding safety check, is at most:
\[
    M+\left\lceil\frac{2}{M}\right\rceil M
    \le 2+2M\le4.
\]
This concludes the proof.
\end{proof}

\subsection{Proof of Theorem~\ref{lem:pricing-upper}}
\label{app:pricing-upper}
\begin{proof}
We first bound the number of completed exploration blocks. Recall that, before starting each block, Algorithm~\ref{alg:robust-pricing} saves the current values of $a$ and $\mathbf b$ onto the stack $\mathcal H$. Whenever a rollback occurs, the algorithm restores exactly the values of $a$ and $\mathbf b$ at the beginning of the most recent exploration block that has yet to be undone.

Consider now the sequence of completed exploration blocks obtained by removing all the blocks undone by a rollback. The remaining blocks follow exactly the update rules of the exploration procedure described in Section~\ref{sec:product-design}, starting from $a=0$ and $b_i=1$ for every $i\in[n]$. Recall that Lemma~\ref{lem:core-depth} holds for any sequence of binary responses, regardless of whether they are corrupted. Thus, the number of remaining blocks is at most $Q(T,n)$.

Moreover, each rollback undoes exactly one completed exploration block. By Lemma~\ref{lem:robustness}, the number of rollbacks is at most $C$. Hence, the algorithm completes at most $Q(T,n)+C$ exploration blocks. Since each of them incurs regret at most $5$ by Lemma~\ref{lem:block-regret}, the total regret incurred over all completed exploration blocks, including their preceding safety checks, is at most $5(Q(T,n)+C)$.

It remains to account for the regret incurred in the following rounds.

\begin{itemize}
    \item \textbf{Unfinished exploration block.} At most one exploration block can be interrupted by the horizon $T$. By Lemma~\ref{lem:block-regret}, its regret is at most $4$. This bound also covers the case in which the horizon ends immediately after a successful safety check with $S\neq\emptyset$.

    \item \textbf{Failed safety checks.} By Lemma~\ref{lem:robustness}, at most $C$ safety checks fail. Since each of these rounds incurs regret at most $1$, their total contribution to the regret is at most $C$.

    \item \textbf{Successful safety checks with $S=\emptyset$.} In each of these rounds, the algorithm posts $p_t=a$ and observes $\sigma_t=1$. By Lemma~\ref{lem:robustness}, the regret incurred at each such round is $v-a\le\varepsilon$. Thus, the total regret incurred over these rounds is at most $T\varepsilon=1$.
\end{itemize}

Combining the previous bounds and recalling that $n=C+1$, we obtain:
\[
\begin{aligned}
    R_T
    \le 5(Q(T,C+1)+C)+4+C+1=\mathcal{O}\left(
        C+\frac{(C+1)\log(2+\log T)}
        {\log(C+2)}
    \right).
\end{aligned}
\]
This concludes the proof.
\end{proof}

\subsection{Proof of Theorem~\ref{cor:pricing-lower}}

\begin{proof}
Fix an arbitrary deterministic algorithm for robust pricing which works with corruption $C$. By \citet[Lemma~5.3]{Gupta2025}, we can construct a deterministic algorithm for independent online product design with $n=C+1$ products whose worst-case regret is at most that of the robust pricing algorithm.

Consequently, any lower bound on the regret of deterministic algorithms for independent online product design with $n=C+1$ products also applies to deterministic robust pricing algorithms with corruption budget $C$. Thus, applying Theorem~\ref{cor:product-lower} with $n=C+1$, we obtain:
\[
\begin{aligned}
    R_T=\Omega\left(
        (C+1)+\frac{(C+1)\log(2+\log T)}
        {\log(C+2)}
    \right)=\Omega\left(
        C+\frac{(C+1)\log(2+\log T)}
        {\log(C+2)}
    \right).
\end{aligned}
\]
This concludes the proof.
\end{proof}

\end{document}